\pdfoutput=1
\documentclass[10pt,letterpaper]{article}
\usepackage[T1]{fontenc}
\PassOptionsToPackage{table}{xcolor}
\usepackage[pagenumbers]{agilab}
\usepackage{array,microtype,tcolorbox}
\usepackage[ruled,vlined,linesnumbered]{algorithm2e}
\usepackage[pagebackref,breaklinks,colorlinks,allcolors=wagiblue]{hyperref}

\wagilogo{\includegraphics[height=0.27in]{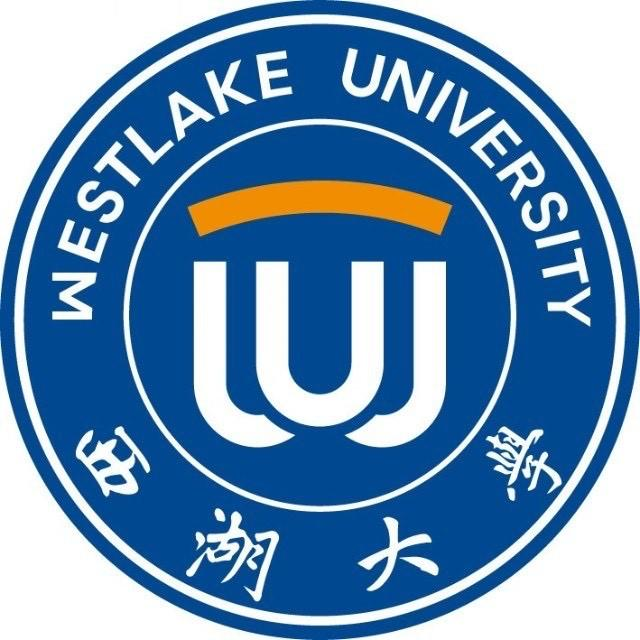}}

\newcommand{\method}{World2Code}
\newcommand{\papertitle}{World2Code:\\ Rethinking the Role of Video Diffusion in Code World Models}
\newcommand{\paperauthors}{Xuechen Wang, Yangguang Zhang, Yanming Yang, Bingshan Hu, Wenguan Wang, Weiwei Xu, Chi Zhang}
\newcommand{\paperbyline}{%
  Xuechen Wang\textsuperscript{1,*}\quad
  Yangguang Zhang\textsuperscript{1,*}\quad
  Yanming Yang\textsuperscript{1}\quad
  Bingshan Hu\textsuperscript{1}\\
  Wenguan Wang\textsuperscript{2}\quad
  Weiwei Xu\textsuperscript{2}\quad
  Chi Zhang\textsuperscript{1,\textdagger}}
\newcommand{\paperaffiliation}{%
  \textsuperscript{1}AGI Lab, Westlake University\qquad
  \textsuperscript{2}Zhejiang University}
\newcommand{\paperemails}{%
  \{wangxuechen, zhangyangguang, yangyanming, hubingshan, chizhang\}@westlake.edu.cn\\
  wenguanwang@zju.edu.cn\quad xww@cad.zju.edu.cn}
\title{\papertitle}
\author{\paperauthors}
\date{}
\hypersetup{pdftitle={World2Code: Rethinking the Role of Video Diffusion in Code World Models},pdfauthor={\paperauthors}}
\newcommand{\methodparagraph}[1]{%
  \par\addvspace{6pt}\noindent\textbf{#1}\hspace{0.75em}\ignorespaces}
\begin{document}
\crefname{figure}{Fig.}{Figs.}

\vspace*{-0.50in}%
\wagibanner
\vspace{4pt}

\begin{tcolorbox}[
  colback=wagiblue!4,
  colframe=wagiblue!40,
  boxrule=0.6pt,
  arc=10pt,
  left=22pt,
  right=22pt,
  top=4pt,
  bottom=4pt,
  before skip=0pt,
  after skip=0pt
]
  {\centering
    {\LARGE\bfseries \papertitle\par}
    \vspace{3pt}
    {\large \paperbyline\par}
    \vspace{1pt}
    {\small \paperaffiliation\par}
    \vspace{1pt}
    {\fontsize{8}{9.5}\selectfont\ttfamily \paperemails\par}
    \vspace{1pt}
    {\footnotesize \textsuperscript{*}Equal contribution\qquad
     \textsuperscript{\textdagger}Corresponding author\par}
    \vspace{1pt}
    {\small \url{https://kevinwang363.github.io/World2Code/}\par}
  }
  \vspace{4pt}
  \centerline{\large\bfseries Abstract}
  \vspace{4pt}
  {\itshape\noindent
Video world models leverage video diffusion models to generate dynamic and interactive virtual worlds, yet struggle to maintain persistent world states and causal consistency. Code World Models (CWMs) address these challenges through executable code and explicit 3D proxies. However, their reliance on detailed geometric proxies makes complex dynamics costly to model and often reduces video models to passive renderers. We introduce \textbf{\method{}}, a framework that integrates coarse-conditioned or freely generated video with inverse code world modeling to achieve both world controllability and generative flexibility. Our key idea is to leverage video models for world creation and dynamic event generation, while using executable code to maintain persistent states and govern causal interactions. Starting from a real-world, coarse-conditioned, or freely generated video, \method{} recovers an executable world with editable physical properties, interaction rules, and autonomous agent policies through geometric reconstruction, semantic reasoning, and physics-based verification. During world evolution, we introduce coarse-grained event proxies that allow video models to synthesize complex motions, interactions, and secondary effects without explicitly modeling every detail. Inspired by recursive self-improvement (RSI), we establish a feedback loop between video generation and inverse world modeling, progressively converting generated content into explicitly controllable world states. Qualitative results across diverse scenes demonstrate that \method{} transforms monocular videos into interactive 3D worlds supporting free exploration, causal interventions, and rich dynamic generation.
\par}
\end{tcolorbox}

\par\medskip
\noindent\begin{minipage}{\linewidth}
  \centering
  \includegraphics[width=0.92\linewidth]{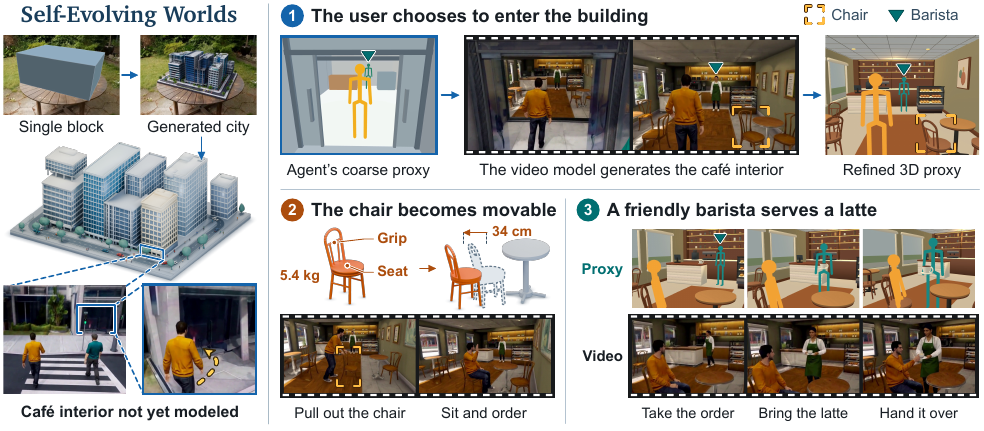}
  \captionsetup{hypcap=false,justification=raggedright,singlelinecheck=false,skip=6pt}
  \captionof{figure}{\textbf{World2Code turns generated video into an interactive world.} A single block guides the generation of a tabletop city. We reconstruct its streets, leaving the interiors unmodeled. \textbf{(1)} The dashed arrow marks the user's intended path into the caf\'e. A coarse proxy guides video generation as the user enters. We reconstruct the furnished caf\'e from the resulting video. \textbf{(2)} The five static chairs gain rigid-body dynamics, grip points, and seats. The user pulls one chair out by 34\,cm and sits down. \textbf{(3)} The proxy tracks the barista and the cup as she approaches and serves a latte. The video model synthesizes her gestures and expression.}
  \label{fig:world2code-teaser}
\end{minipage}
\par\medskip

\section{Introduction}
\label{sec:intro}

Building virtual worlds that continuously evolve, respond to user interactions, and support free exploration is an important goal of generative world modeling. Recent advances in video generation have enabled the synthesis of visually realistic videos with rich dynamics~\cite{wan2025wan}. However, as world states are implicitly encoded in generated video sequences, existing video world models still struggle to maintain long-term spatial consistency~\cite{xiao2025worldmem,song2026worldinworld}, track off-screen entities, and reliably predict the consequences of user interventions~\cite{ki2026stateworld,chen2026cwm}. Recently, Code World Models (CWMs)~\cite{chen2026cwm,wang2026cwm2} have emerged as a promising approach to addressing these challenges. The key idea is to decouple world evolution from visual generation by explicitly maintaining 3D scenes, physical states, and interaction rules through executable code, and translating these states into 3D proxies to guide video generation. Such explicit representations allow entities to continue evolving according to their governing rules even when they are outside the current field of view, while ensuring that observations from different viewpoints share a common world state~\cite{ma2026cswm}. More importantly, users can modify initial conditions, physical properties, or interaction rules to explore the counterfactual outcomes of different interventions, providing a foundation for interactive worlds with long-term consistency and causal controllability.

However, the explicit proxy representations that enable such controllability can also limit the generative capabilities of CWMs. To ensure that generated videos follow predefined spatial layouts and motion patterns, existing approaches often seek to describe objects and their movements in detail through 3D proxies and require video models to closely follow these geometric constraints~\cite{chen2026dar,cao2026fourdirector}. While effective for well-defined structures and rigid-body motion, this approach faces two closely related challenges when modeling complex real-world dynamics. First, explicitly modeling articulated human motion, multi-agent interactions, fine-grained physical contact, and secondary effects such as debris, smoke, flames, and reflections requires substantial effort in 3D asset creation, animation, and physical simulation~\cite{gomeznogales2026coarsetoreal}. This cost grows rapidly with the diversity of scenes and interactions. Second, synthesizing these complex dynamics is precisely one of the strengths that pretrained video models acquire from large-scale video data~\cite{wan2025wan,wang2026cwm2}. Overly detailed and rigid geometric constraints can suppress their ability to leverage learned spatiotemporal priors to generate natural motion and rich visual details, effectively reducing them to passive renderers that add visual appearance to predefined geometry and motion~\cite{hou2026worlddraft,tang2026proxygenbench}. Consequently, pursuing greater controllability in existing CWMs can increase the cost of world construction while leaving much of the generative potential of video models underutilized.

Motivated by these limitations, we aim to combine the complementary strengths of code world models and video generation models to achieve both world controllability and generative flexibility while reducing the cost of explicitly modeling complex environments. Specifically, we seek to preserve the ability of CWMs to control persistent states, spatial structures, and causal interactions while fully leveraging pretrained video models to create diverse scenes and synthesize complex motions and dynamic events.

To this end, we introduce \textbf{\method{}}, a framework that integrates coarse-conditioned or freely generated video with inverse world modeling. We begin from a real-world monocular video or a video synthesized by a video model either freely or under minimal coarse spatial guidance, such as a single placeholder box. Although generated videos may exhibit physical inaccuracies and state inconsistencies, we can reverse-engineer them into executable code worlds with explicit states, editable physical properties, and the ability to evolve over time. As the world evolves, we further introduce coarse-grained event proxies to guide video models in synthesizing complex dynamic events without explicitly modeling every participating entity and its detailed motion. When finer control over specific elements of a generated event is desired, the same inverse modeling process can be recursively applied to the generated video, converting implicitly generated content into explicit, manipulable world representations. This allows the granularity of explicit control to be adjusted according to user requirements.

To transform a video depicting a particular sequence of events into an interactive world that can respond to novel interventions, we first need to recover the underlying scene structure and mechanisms governing its evolution. Our key idea is to combine geometric estimation with agent-based semantic reasoning to recover the composition of the world from spatial observations and infer its governing mechanisms from temporal evidence. Specifically, we reconstruct a metric 3D scene with independently manipulable parts and leverage video dynamics and physical commonsense to infer object properties, interaction rules, and autonomous agent policies, which are collectively expressed as executable code. We further employ physics-based verification to iteratively identify and correct inconsistent configurations arising from limited observations or inaccuracies in the input video. This enables the reconstructed world to evolve beyond the trajectories observed in the original video under different initial conditions and user interventions, supporting free exploration, continuous interaction, and counterfactual reasoning. Moreover, when users edit visual appearance or environmental conditions change, such as an asphalt road turning into ice, the same inverse reasoning updates the corresponding physical properties so that subsequent interactions remain physically consistent.

To preserve world controllability while fully exploiting the generative capabilities of video models, we extend their role from object-level geometric rendering to event-level dynamic generation. Our key insight is that the granularity of explicit constraints should depend on how individual attributes affect spatial consistency and future world evolution. We retain fine-grained geometric representations for critical structures that determine spatial layouts, physical contacts, and causal states. For complex dynamic events, we instead use coarse-grained event proxies to specify when and where an event occurs and what it involves, allowing video models to jointly synthesize the detailed motions of multiple participants, their interactions, and associated secondary effects. This division of labor reduces the need to explicitly model complex dynamics and allows video models to fully leverage their spatiotemporal priors, shifting their role from passive renderers to active event generators.

We evaluate \method{} across diverse static and dynamic scenes in both indoor and outdoor environments. Our qualitative results illustrate how \method{} turns monocular observations into interactive 3D worlds where the spatial layout remains coherent as users manipulate objects and the video model synthesizes detailed motion.

Our main contributions are summarized as follows:
\begin{itemize}[before=\interlinepenalty10000]
  \item \textbf{A unified formulation of inverse modeling and event-level generation.} We pair inverse code world modeling with multi-granularity event proxies, delegating persistent spatial structure and causal rules to executable code while leveraging pretrained video models for scene creation, articulated motion, and dynamic event synthesis.
  \item \textbf{A closed-loop framework for inverse code world modeling.} We present \method{}, which integrates executable world mechanism recovery from video and event-proxy-guided dynamic generation into a unified framework for world reconstruction, continuous evolution, and causal intervention, while supporting physically consistent visual edits.
  \item \textbf{Qualitative demonstrations across diverse scenes.} We qualitatively demonstrate \method{} across diverse indoor and outdoor interactive scenes, spanning event-level dynamic generation, recursive world expansion with persistent object states, and physically consistent surface edits.
\end{itemize}

\section{Related Work}
\label{sec:related-work}

\paragraph{Code world models.}
Interactive video models learn how user actions shape future frames directly in pixel or latent space~\cite{menapace2021playablevideo,menapace2022playableenvironments,bruce2024genie,valevski2025gamengen}. To achieve more structured and interpretable dynamics, another line of research encodes game rules inferred from footage~\cite{guzdial2017gameengine,goel2026fae} or state transitions learned from interaction traces~\cite{tang2024worldcoder,dainese2024gifmcts,piriyakulkij2025poeworld,bai2026visualpatchworld,tong2026playsmith} into executable programs. Building on this idea, CWMs decouple persistent state engines~\cite{chen2026cwm,huang2026pwm,fang2026coder,ki2026stateworld,zhai2026worldruler} from video models that synthesize visuals conditioned on 3D proxies~\cite{wang2026cwm2,fang2026solarrenderer,wu2026boxworld,zhang2026zing,zhang2026matrixgame4,zhang2026vidus3}, enabling live world editing~\cite{wu2026fastcwm,fang2026worldscape} and synchronized multi-player views~\cite{li2026cocodeworld,ma2026cswm}. Existing CWM frameworks largely author virtual worlds from scratch and rely on dense geometric proxies that restrict video models toward passive rendering. \method{} instead reverses this pipeline for real-world, coarse-conditioned, and freely generated monocular videos, unifying inverse mechanism recovery, interactive simulation, and event-level generation on top of pretrained proxy-conditioned video backbones.

\paragraph{From images and videos to interactive proxies.}
Recovering controllable 3D worlds from visual observations has progressed from single-image layout and geometry estimation~\cite{nie2020total3d,yao2025cast,fang2026spatialcrafter,li2026recursivecwm} or articulated asset reconstruction~\cite{chen2024urdformer,lv2026articutable,he2026neoworldpro,wu2026rift} to dynamic video reconstruction that captures 3D motion~\cite{wang2025shapeofmotion,chu2024dreamscene,wu2025cat4d,chen2026ovow} and exposes editable object and camera trajectories~\cite{gong2026proxyverse,wang2026kepler4d,chang2026mave}. Moving toward physical interactivity, recent methods further estimate collision geometry~\cite{xia2024video2game,xie2025vid2sim,xia2025holoscene,xia2026simrecon,xia2026fire3d}, joint kinematics~\cite{le2025articulateanything,zhang2026trackarticulate,guo2026articulat3d,zhou2025monomobility}, functional part links~\cite{peng2026egofun3d}, or physical parameters for resimulation~\cite{monszpart2016smash,qiao2022neuphysics,yang2026physmind,yue2026videophysedit,fox2026physcoder,wang2026codeasworlds}, alongside benchmarks that separate trajectory accuracy from contact validity and task completion~\cite{shen2026fourdcodebench,sun2026asset4dbench,shao2026physcodegym,tang2026video2world}. Most closely related to our work, Mundo reconstructs scenes from multiple context views to simulate instructed actions~\cite{luo2026mundo}, while WorldScape 3.0 supports live interaction from monocular video~\cite{fang2026worldscape}. In contrast, \method{} infers physical interactions, geometry-grounded functional affordances, and autonomous agent decision policies from a single monocular video, producing an executable code world that evolves continuously after user takeover and adaptively updates physical parameters when scene appearance is edited.

\paragraph{Proxy granularity in video generation.}
Spatial conditioning signals for video generation span a wide spectrum, ranging from motion trajectories~\cite{wang2024motionctrl,wu2024draganything,geng2025motionprompting} and bounding boxes~\cite{wang2024boximator,bhat2026loosecontrolvideo} to dense geometric buffers~\cite{nvidia2025cosmostransfer,huang2026gwr,chen2026dar,gu2025das}. This spectrum reflects a fundamental trade-off: coarse proxies delegate local motion synthesis to the video backbone~\cite{gomeznogales2026coarsetoreal,cao2026fourdirector,he2026gamewm}, whereas finer geometry better preserves spatial structure at the cost of restricting appearance changes~\cite{hou2026worlddraft,tang2026proxygenbench}. To balance these extremes, recent studies vary geometric detail per entity~\cite{wang2026cwm2,liu2026mallea}, refine local contact geometry~\cite{luo2026mundo}, or pair coarse human proxies with action prompts~\cite{ji2026codadavinci}. Extending this principle to inverse world modeling, \method{} systematically couples fine-grained scene meshes with lightweight coarse dynamic proxies and aligned action prompts, allowing downstream video backbones to act both as faithful renderers for static environments and as active event generators for expressive subjects and secondary effects.

\section{Method}
\label{sec:method}

Given a real-world, coarse-conditioned, or freely generated monocular video $V_0$, along with an optional user interaction request $u$ and an optional target camera trajectory $v$ at each turn, \method{} co-evolves an executable code world $W$ and video observations as complementary representations of the same environment. The executable world maintains spatial structures, entity states, and governing rules. The video model uses conditions derived from simulated states and events to refine scene details and synthesize dynamic events. Newly generated videos, in turn, serve as visual observations for subsequent on-demand modeling, enabling both the scope and granularity of explicit control to expand dynamically with user interactions.

\begin{figure*}[tbp]
  \centering
  \includegraphics[width=\linewidth]{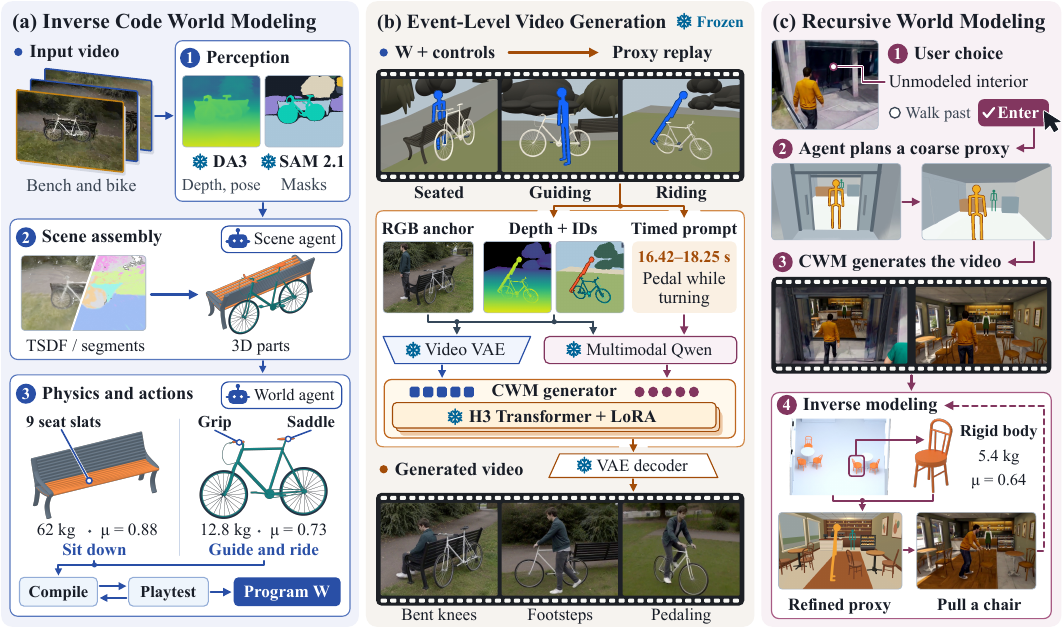}
  \caption{\textbf{Overview of World2Code.} (a) The scene agent reconstructs parts from depth, camera poses, and mask proposals. The world agent assigns each rigid body a mass and friction coefficient $\mu$ for simulation. Nine slats form the bench seat. Riding uses kinematic control. (b) A separate RGB anchor supplies the rider's appearance. The pretrained video generator uses replay depth, semantic IDs, and timed prompts to synthesize limb motion. (c) The interior is initially unmodeled. When the user chooses to enter, the planning agent specifies a coarse proxy for the room and its occupants. The pretrained video generator synthesizes the entry video, shown as paired frames at 2.08 and 4.04 s. The refined proxy models all five chairs as independent rigid bodies. The dashed arrow indicates optional feedback.}
  \label{fig:overview}
\end{figure*}

\looseness=-1 As illustrated in Figure~\ref{fig:overview}, the framework is organized into three core components centered around the shared executable world $W$. During initialization, \textbf{Inverse Code World Modeling} (Section~\ref{sec:method-scene}) recovers scene structure from $V_0$ and infers and verifies the underlying governing mechanisms to construct $W$. During online rollout, $W$ advances the simulation autonomously or under an optional user request $u$, yielding a viewpoint-agnostic global state trajectory $S$ and event log $E$. \textbf{Event-Level Video Generation} (Section~\ref{sec:method-conditioning}) then encodes $(S, E)$ along a specified or system-generated camera trajectory $v$ into a view-dependent event proxy $\mathcal{Q}_v$, guiding the video model to refine the scene and synthesize the resulting video $\widehat{V}_v$. When exploration enters unmodeled regions or interactions exceed the current coverage of $W$, \textbf{Recursive World Modeling and Evolution} (Section~\ref{sec:method-recursion}) leverages the video model to synthesize novel scene observations and recursively applies inverse modeling to integrate the required entities and behavioral rules into $W$.

\subsection{Inverse Code World Modeling}
\label{sec:method-scene}
\label{sec:method-dynamics}

\looseness=-1 A monocular video $V_0$ captures a single trajectory under specific initial conditions. Multiple underlying mechanisms may explain this trajectory yet diverge under novel interventions. We first reconstruct entities and their initial spatial relations from video. To recover and infer the governing mechanisms, we combine observed pre- and post-interaction states with physical priors. For example, even if the video shows only a parked bicycle, the world agent can use the geometry of the saddle and handlebars to enable mounting and riding on request. We test candidate mechanisms under counterfactual interventions to select an executable world $W$.

As illustrated in Figure~\ref{fig:world-engine}, we organize $W$ as a hierarchical world engine, $W = (\mathcal{X}_0, \mathcal{P}, \mathcal{M}_{\mathrm{ctrl}}, \mathcal{R}_{\mathrm{int}}, \Pi)$, where $\mathcal{X}_0$ denotes the reconstructed scene and initial state, and four stacked layers operate over a shared world state: a physics solver $\mathcal{P}$, motion control $\mathcal{M}_{\mathrm{ctrl}}$, interaction rules $\mathcal{R}_{\mathrm{int}}$, and decision policies $\Pi$. The engine activates only the layers required by each entity's behavior, unifying simple rigid interactions and complex multi-actor dynamics within a single architecture. The world agent draws from a property and mechanism pool spanning geometry and topology, kinematics and joints, contact and material physics, functional abilities, and autonomous policies.

\begingroup
\setlength{\textfloatsep}{14pt plus 2pt minus 2pt}
\begin{figure}[tbp]
  \centering
  \includegraphics[width=\linewidth]{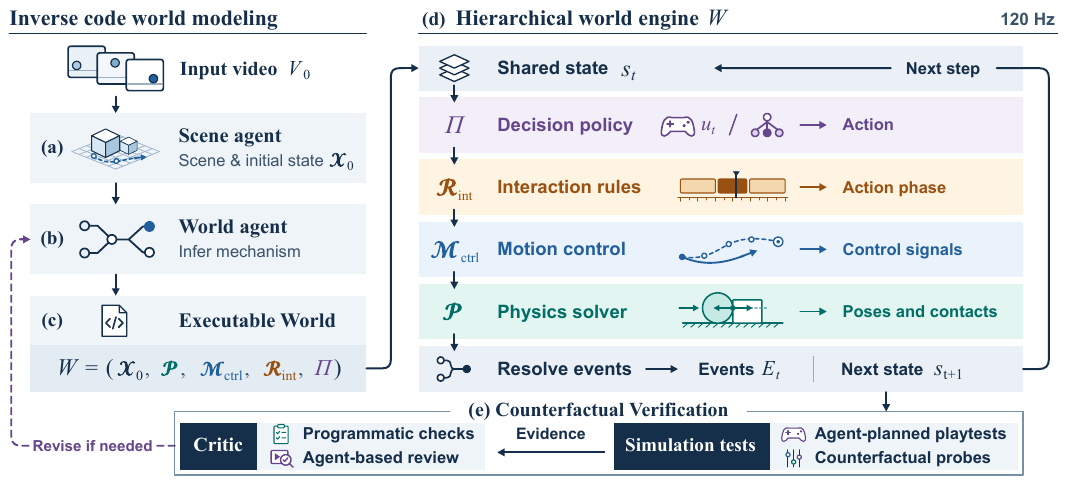}
  \caption{\textbf{Inverse code world modeling and execution.} (a)~The scene agent recovers the scene and initial state $\mathcal{X}_0$ from $V_0$. (b)~The world agent infers interaction mechanisms from observed state changes. (c)~The reconstructed scene, initial state, and inferred mechanisms form the executable world $W$. (d)~At 120~Hz, the engine applies interaction rules, motion control, and physics to actions selected by the user or a policy, yielding the next state $s_{t+1}$ and events $E_t$. (e)~Counterfactual tests vary initial conditions or control inputs. The critic uses programmatic checks and agent review of playtests to guide revisions, as indicated by the dashed arrow.}
  \label{fig:world-engine}
\end{figure}

\methodparagraph{Scene Geometry and Initial State Recovery.} Static scene geometry provides a unified spatial reference for multi-view observations and physical contact, establishing $\mathcal{X}_0$ (Figure~\ref{fig:world-engine}a). Using depth maps and camera poses from Depth Anything~3~\cite{lin2025depthanything3}, we apply TSDF fusion~\cite{curless1996volumetric} in a common metric frame to reconstruct detailed 3D meshes that preserve object silhouettes, surface contours, and architectural openings such as doors and windows. Guided by mask proposals from SAM~2.1~\cite{ravi2025sam2}, the scene agent segments independently movable parts from the static structure, assigns unique identifiers, and infers support relations from vertical bounding-box clearance and horizontal projection overlap. For ground-moving entities, we back-project the bottom-center of their bounding boxes across sampled frames onto the supporting surface to estimate initial positions, orientations, and velocities.

\methodparagraph{Kinematic and Physical Property Inference.} The world agent infers kinematic constraints and physical parameters for $\mathcal{P}$ and $\mathcal{M}_{\mathrm{ctrl}}$ from video. Based on part connectivity and relative motion, we first estimate joint types and axes; because observed video motion typically spans only a subset of a part's full articulation range, we then sample along candidate articulation paths with collision checking to refine pivot locations, offsets, and travel limits, preserving valid motion ranges while minimizing geometric modifications. Guided by object dimensions and materials, we further assign bounded physical priors to mass, friction coefficients, and restitution coefficients. Given a pair of aligned visual observations, the world agent identifies changes in environmental conditions and object materials, localizes affected entities via instance masks, and selectively updates their physical properties when supported by sufficient visual evidence.

\methodparagraph{Interaction Rule and Autonomous Policy Inference.} To capture brief interactions and infer $\mathcal{R}_{\mathrm{int}}$ and $\Pi$, we supplement uniform temporal sampling with dense observations around frame-difference peaks, recording participating entities alongside their pre- and post-interaction state changes. To infer how interacting entities respond to one another (Figure~\ref{fig:world-engine}b), the world agent compares candidate interaction rules against observed state changes. For each rule, it predicts outcomes under perturbed inputs and computes a score by subtracting the number of counterexamples from the summed confidence of supporting events. These scores guide the synthesis of executable event programs. An event program may decompose an action into wind-up, active, and recovery phases, evaluating outcomes based on inter-entity distance, resource states, and response timing. Autonomous actors select subsequent actions through prioritized checks over the current world state and the other participant's action phase.

\methodparagraph{Program Execution and Counterfactual Verification.} We combine the reconstructed scene and initial state $\mathcal{X}_0$ with the inferred mechanisms to build the executable world $W$ (Figure~\ref{fig:world-engine}c). Binding interaction rules to roles allows different entities to initiate the same interaction. At each fixed 120~Hz simulation step, the hierarchical engine executes top-down over the shared state $s_t$ (Figure~\ref{fig:world-engine}d): user inputs or decision policies $\Pi$ select an action, interaction rules $\mathcal{R}_{\mathrm{int}}$ advance its timing phase, and motion control $\mathcal{M}_{\mathrm{ctrl}}$ steers the actor. The Rapier physics solver~\cite{dimforge2025rapier} $\mathcal{P}$ integrates motion, resolves collisions, and provides geometric queries. Interaction programs further evaluate action phases, reachability, height differences, and occlusion to determine interaction outcomes. Event resolution then updates entity states and logs triggered events. Given the current global state $s_t$ and control input $u_t$, the single-step state transition is defined as:
\begin{equation}
  (s_{t+1}, E_t) = F_W(s_t, u_t),
  \label{eq:transition}
\end{equation}
where $s_{t+1}$ denotes the updated global state and $E_t$ records the events occurring at step $t$. Iteratively applying Eq.~\eqref{eq:transition} yields the global state trajectory $S = \{s_t\}$ and event sequence $E = \{E_t\}$.

\looseness=-1 We test the executable world under counterfactual interventions by varying initial conditions or control inputs (Figure~\ref{fig:world-engine}e). We check whether the resulting events and state transitions follow the inferred rules beyond the observed trajectory. Programmatic checks detect physical anomalies such as joint locking, initial penetration, and static drift. The critic combines these diagnostics with agent-based playtest reviews to guide revisions. \method{} then re-runs the tests and selects the candidate with the fewest verification failures and highest physical stability. The selected program $W$ continuously evolves all entities both inside and outside the field of view, enabling different viewpoints of the same interaction to share an identical global state trajectory $S$ and event~set~$E$.

\endgroup

\begingroup
\SetKwInOut{Input}{Input}
\SetKwInOut{Output}{Output}
\SetKw{Continue}{continue}
\SetKw{Emit}{output}
\SetKwComment{Note}{$\triangleright$\ }{}
\DontPrintSemicolon
\SetArgSty{textnormal}
\SetNlSty{textnormal}{}{}
\SetAlgoNlRelativeSize{-1}
\SetCommentSty{textnormal}
\SetAlFnt{\footnotesize}
\SetInd{0.5em}{1em}
\begin{algorithm}[!t]
\caption{Interaction-Driven Recursive World Modeling and Evolution}\label{alg:recursive-world}
\Input{Initial video $V_0$ and turns $(u,v)$ with an optional request $u$ and a specified or generated camera path $v$}
\Output{World program $W$, current state $s$, and video $\widehat V_v$ for each successful turn}
$W \gets \mathcal I(V_0),\quad s \gets \mathrm{InitState}(W),\quad H \gets \langle V_0\rangle$\Note*[r]{Section~\ref{sec:method-scene}}
\ForEach{turn $(u,v)$}{
  \If{$(u,v)$ explores a region absent from both $W$ and $H$}{
    $\widehat V_v \gets \mathrm{GenerateView}(\mathrm{Plan}(W,s,u,v),v)$\Note*[r]{No prior simulation of the region}
    $H \gets H \mathbin{\Vert} \langle\widehat V_v\rangle$\;
    \lIf{only a view is needed and no state update is required}{\Emit $(W,s,\widehat V_v)$ and \Continue}
  }
  $M \gets \mathcal R(u)\setminus\mathcal C(W)$\Note*[r]{$\mathcal R(\varnothing)=\varnothing$ for autonomous rollout}
  \If{$M\ne\varnothing$}{
    $O \gets \mathrm{Retrieve}(H,M)$\Note*[r]{Use relevant original or generated observations}
    \lIf{$O=\varnothing$}{\Continue}
    $\Delta W \gets \mathcal I(O\mid M)$\Note*[r]{Model only the missing components}
    $(W',s') \gets \mathrm{Merge}(W,s,\Delta W)$\Note*[r]{Preserve existing identities and states}
    \lIf{$\neg\mathrm{Verify}(W',s')$ \textbf{or} $\mathcal R(u)\not\subseteq\mathcal C(W')$}{\Continue}
    $(W,s) \gets (W',s')$\;
  }
  $(s_{\mathrm{end}},S,E) \gets \mathrm{Simulate}(W,s,u)$\Note*[r]{Iterate Eq.~\eqref{eq:transition}}
  $s \gets s_{\mathrm{end}}$\Note*[r]{Carry the final state into the next turn}
  $(I_0^v,\mathcal Q_v) \gets \mathrm{BuildConditions}(S,E,v,H)$\Note*[r]{Section~\ref{sec:method-conditioning}}
  $\widehat V_v \gets \mathcal G_{\mathrm{vid}}(I_0^v,\mathcal Q_v)$\Note*[r]{Eq.~\eqref{eq:diffusion}}
  $H \gets H \mathbin{\Vert} \langle\widehat V_v\rangle$\;
  \Emit $(W,s,\widehat V_v)$\;
}
\end{algorithm}
\endgroup

\subsection{Event-Level Video Generation}
\label{sec:method-conditioning}

Simulation determines when an interaction occurs and how it alters world states, whereas realizing that interaction in 3D space requires coordinating multi-agent articulation, contact timing, and physical impact responses. We employ a pretrained proxy-conditioned video generator $\mathcal{G}_{\mathrm{vid}}$ and allocate control granularity according to each attribute's impact on spatial layout and subsequent evolution: structures governing spatial consistency receive fine-grained geometric constraints, whereas interactions realizable through diverse motions are specified by participants, timing, and known outcomes, delegating fine-grained motion synthesis to the generator.

\methodparagraph{Multi-Granularity Event Proxies.} We project the simulated state trajectory $S$ along the target camera trajectory $v$ to obtain a frame-aligned geometric sequence. Static scenes and key components governing contact and occlusion retain fine-grained meshes, whereas dynamic agents engaged in complex interactions are represented by coarse geometry and global motion trajectories; for instance, the simulator maintains human colliders to resolve contact while the visual proxy follows only root translation and orientation without driving per-frame limb articulation.

To convey interaction semantics atop coarse geometry, we use visibility checks via camera projection to select events in the current view. We associate each event with its participating entities in the geometric sequence using their identifiers and localize temporal segments from event timestamps. A captioning agent translates the actions, interacting targets, and known outcomes within each segment into natural-language descriptions. Together with the aligned geometric sequence over corresponding intervals, these descriptions constitute the event proxy $\mathcal{Q}_v$.

\methodparagraph{Event-Guided Generation.} We construct a view-aligned initial frame $I_0^v$ by combining a reference image with the initial geometric projection under viewpoint $v$, and feed it alongside the event proxy $\mathcal{Q}_v$ into the generator:
\begin{equation}
  \widehat{V}_v = \mathcal{G}_{\mathrm{vid}}(I_0^v, \mathcal{Q}_v).
  \label{eq:diffusion}
\end{equation}

{\clubpenalty=10000
Conditioned on $I_0^v$ for visual appearance, the generator adds unmodeled furnishings and lighting details consistent with the spatial layout. Guided by the event descriptions, it synthesizes actions such as pedaling motion and reaching gestures, along with physical responses and secondary visual effects such as weapon impact flashes.\par}

\subsection{Recursive World Modeling and Evolution}
\label{sec:method-recursion}

Event-level generation allows the video model to synthesize new spatial structures, entities, and dynamic events within the constraints of the existing world. This content initially appears only in the generated video. To make it part of the executable world, we recursively apply inverse code world modeling to the generated observations. This feedback loop extends the explicit world representation as needed, enabling exploration and interaction beyond the scope of the initial reconstruction.

\methodparagraph{Exploration and On-Demand Modeling.} As exploration paths and interaction requirements are difficult to predict, we extend the modeled region and refine the level of control as needed. When a user enters an unobserved region, the video model combines a coarse scene plan from the planning agent with the existing spatial context to generate new layouts, objects, and characters. As users explore and interact with the scene, we apply inverse modeling to infer the physical properties, interaction rules, and autonomous behaviors needed for their actions.

For example, when a user enters a previously unmodeled caf\'e from the street, the video model can generate the interior, its furnishings, and its occupants. From these generated views, we reconstruct the room geometry and model the furniture as interactive objects, allowing the user to explore the interior, pull out a chair, and sit down.

\methodparagraph{Recursive World Evolution.} We maintain the executable world $W$, its current state $s$, and a growing history of video observations $H$. For a request $u$, let $\mathcal{R}(u)$ denote the entities, state variables, and mechanisms required to execute $u$, and let $\mathcal{C}(W)$ denote those already represented in $W$. The components that require further modeling form the set
\[
  M = \mathcal{R}(u) \setminus \mathcal{C}(W).
\]
When $M\neq\varnothing$, we retrieve relevant video clips $O$ from $H$ and apply the inverse modeling procedure of Section~\ref{sec:method-scene} to the missing components, yielding a local update
\[
  \Delta W = \mathcal{I}(O\mid M).
\]
After aligning the new geometry with $W$ and verifying the inferred mechanisms, we integrate $\Delta W$ into the world while preserving the identities and states of existing entities.

As shown in Algorithm~\ref{alg:recursive-world}, simulation carries the world state forward from one turn to the next, while each generated video supplies new observations for inverse modeling. The world thus evolves according to its spatial structure and governing rules, while recursive inverse modeling extends it to new regions, incorporates new entities, and enables finer control over their behavior.

\section{Experiments}
\label{sec:experiments}

\subsection{Experimental Setup}
\label{sec:exp-setup}

We build directly on pretrained proxy-conditioned video generation models, including the CWM video generator~\cite{chen2026cwm} and Invoker-Render~\cite{wang2026cwm2}, without additional training or fine-tuning. \looseness=-1 Our agents use GPT-6.2 Sol via API calls, with the reasoning effort set to \texttt{high}.

\methodparagraph{World Reconstruction and Interactive Rollout.} Given a monocular input video, our agents reconstruct the 3D scene, infer its dynamics and interaction rules, and compile them into an executable world. Control inputs are supplied either by human players or by a coding agent running in OpenAI Codex, and the resulting proxy sequence is recorded from a chosen camera viewpoint.

\methodparagraph{Video Generation.}\looseness=-1 We run video inference on a single NVIDIA A100 GPU. Video synthesis is conditioned on the recorded proxy sequence, an appearance reference image, and time-aligned prompts. By default, we use the first frame of the input video as the reference image; when removing HUD overlays, inserting new characters, or customizing scene appearance is required, we edit the reference frame using the image generation tool integrated in Codex. The captioning agent automatically generates time-aligned prompts from events visible in the current view.

\clearpage
\begingroup
\setlength{\textfloatsep}{10pt}
\setlength{\intextsep}{10pt}

\subsection{Qualitative Results}
\label{sec:exp-qualitative}

\addvspace{\smallskipamount}\noindent\textbf{Event-Level Video Generation.} Figure~\ref{fig:world-rollouts} evaluates the division of labor between multi-granularity proxies and event-level generation across five indoor and outdoor scenes. In the park, museum, and kitchen scenes, the world agent equips relevant objects with interaction mechanisms, such as pushing and riding a bicycle or opening a refrigerator door. The resulting proxies specify key object motions and coarse actor trajectories, while the video model synthesizes detailed body movements such as pedaling, climbing an exhibit, and reaching to open the door. In the Wukong duel scene, secondary visual effects such as impact flashes appear at the weapon contact point in alignment with the simulated collision timing without explicit particle modeling. In the racing scene, the generated red car closely tracks the proxy's cornering and overtaking trajectory.

\begin{figure}[!ht]
  \centering
  \includegraphics[width=\linewidth,height=.745\textheight,keepaspectratio]{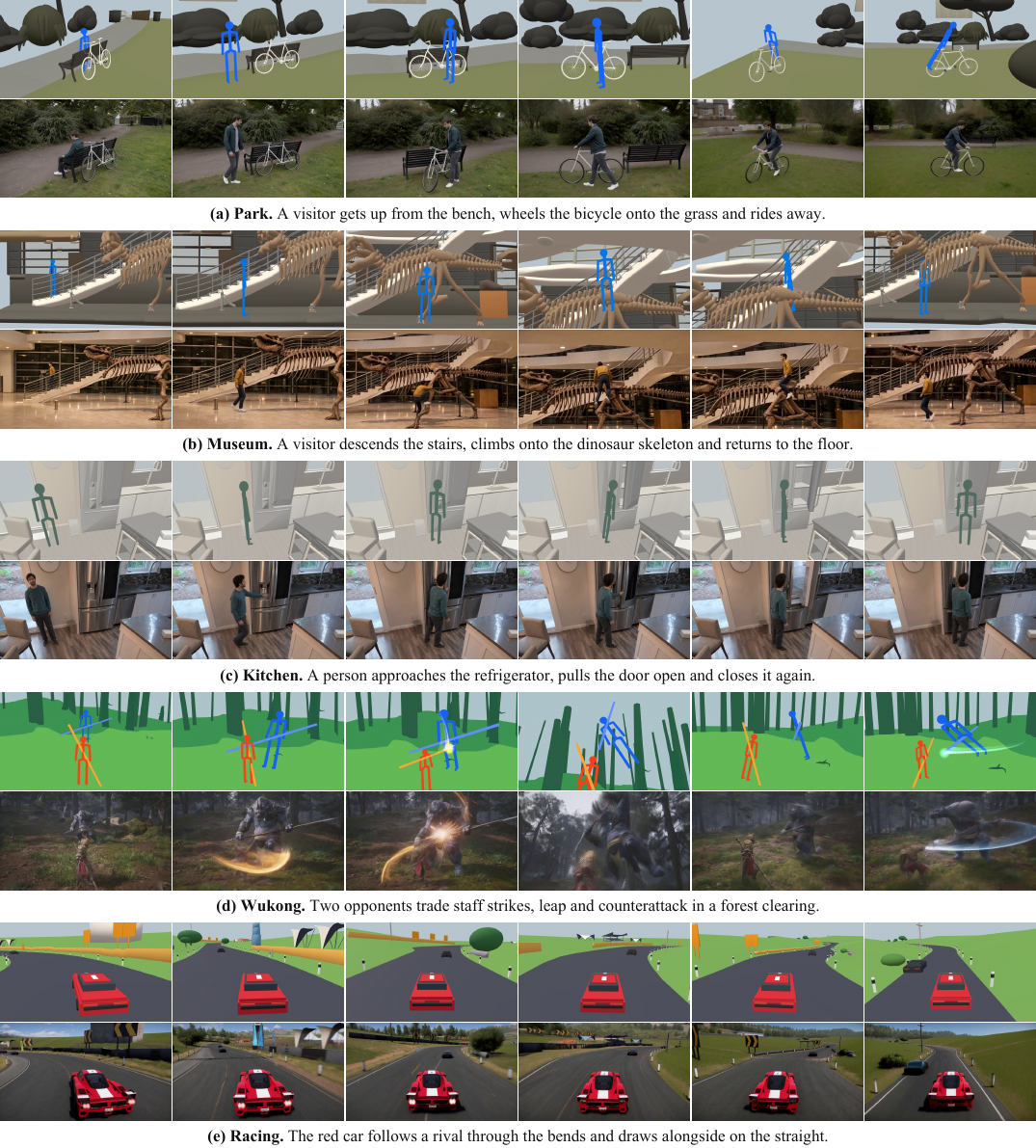}
  \captionsetup{width=.86\linewidth,skip=8pt}
  \caption{\textbf{Interactive rollouts across five scenes.}
  Each sequence shows six moments in chronological order. The upper row shows the proxy and the lower row shows the corresponding generated frames. The proxy specifies the motion of the bicycle, the refrigerator door, and the vehicles, while the video model supplies details such as pedaling and impact effects.}
  \label{fig:world-rollouts}
\end{figure}
\clearpage
\addvspace{\smallskipamount}\noindent\textbf{Recursive World Evolution.} Figure~\ref{fig:proxy-evolution} illustrates two progressive capabilities enabled by feeding generated observations back into inverse modeling. First, \emph{unmodeled generated structures become controllable}: continuing from the tabletop miniature city generated from a single box proxy in Figure~\ref{fig:world2code-teaser}, Figure~\ref{fig:proxy-evolution}a shows how furniture that first exists only in generated caf\'e frames is inversely reconstructed into the executable world, enabling chair pulling, seating, and coffee ordering. Second, \emph{model-created objects acquire persistent, mutable state}: in Figure~\ref{fig:proxy-evolution}b, the shelves and groceries synthesized inside an initially empty refrigerator are incorporated into the next-stage proxy to guide an explorer leaping onto a shelf and biting a mango; crucially, the resulting bite mark is retained in subsequent proxy frames, showing that generated content becomes an explicit world entity whose state carries forward across future interactions. Additional demonstrations of miniature worlds and physical edits appear in Appendices~\ref{app:miniatures} and~\ref{app:physical-edits}.

\begin{figure}[!ht]
  \centering
  \includegraphics[width=\linewidth,height=.535\textheight,keepaspectratio]{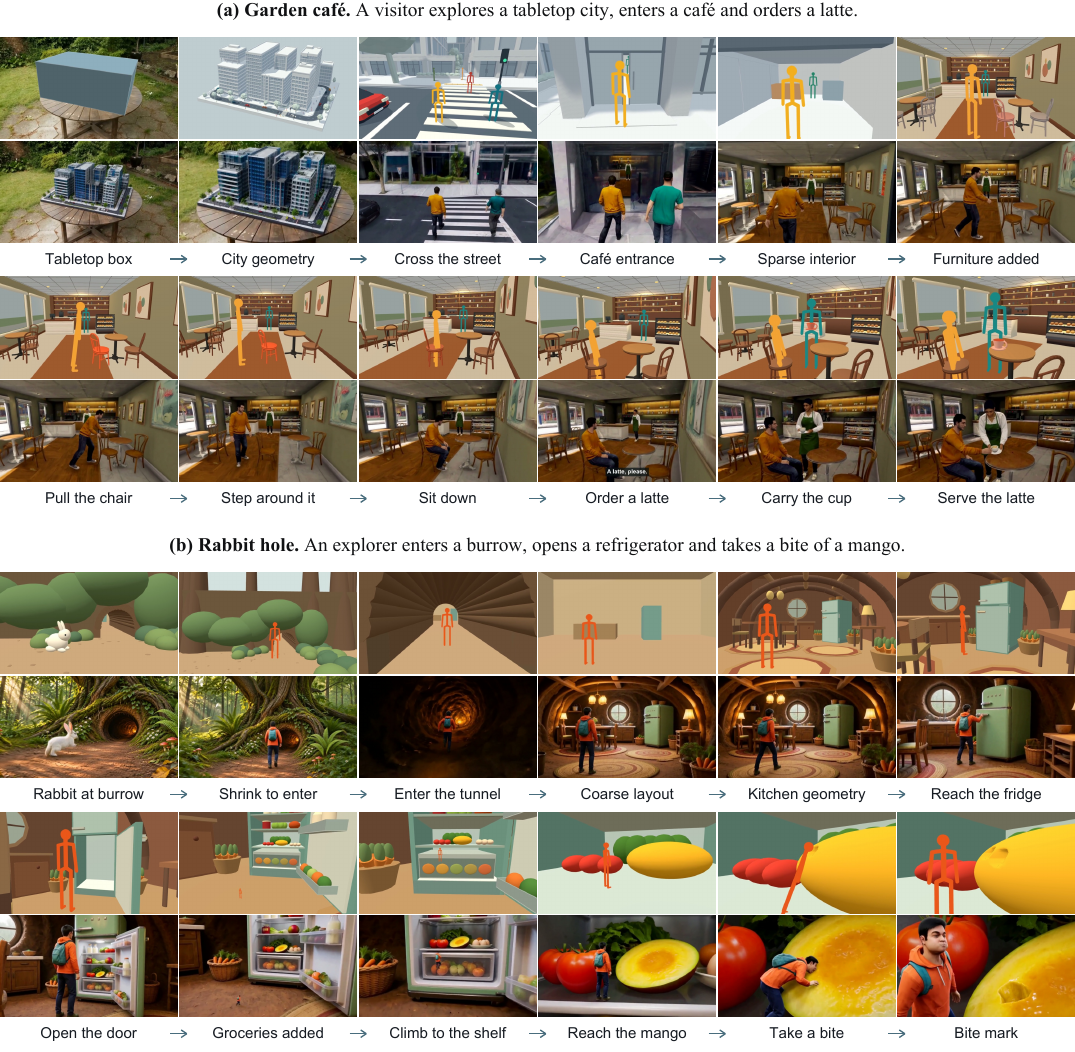}
  \captionsetup{width=.86\linewidth,skip=8pt}
  \caption{\textbf{Proxy evolution through recursive reconstruction.}
  Read each example from left to right across two successive strips. Each column pairs the proxy on top with the generated frame below. In (a), the generated caf\'e supplies the layout for a movable chair and a subsequent coffee delivery. In (b), the video model fills an empty refrigerator. The next proxy places the groceries on shelves and records a bite in the mango.}
  \label{fig:proxy-evolution}
\end{figure}

\par\endgroup

\section{Conclusion}
\label{sec:conclusion}

We present \method{}, a framework that unifies inverse code world modeling with generative world evolution. Starting from a real or generated monocular video, \method{} reconstructs an editable, executable world by recovering its spatial structure and inferring its governing mechanisms. Through multi-granularity event proxies, we preserve explicit control over spatial and causal constraints while allowing video diffusion models to leverage their learned world priors to synthesize rich scene content, complex behaviors, and dynamic events. Recursive inverse modeling further incorporates generated content into the executable world, enabling its continued evolution. Our work suggests a broader role for video diffusion in code world models, moving beyond passive rendering toward active generation and the continual construction of interactive worlds.

\clearpage

{\small
\bibliographystyle{agilab-links}
\bibliography{references,intro-extra}
}

\clearpage
\appendix
{\centering\LARGE\bfseries Appendix\par}
\section{Miniature Worlds}
\label{app:miniatures}

\begin{figure}[!htbp]
  \centering
  \includegraphics[width=\linewidth,height=.766\textheight,keepaspectratio]{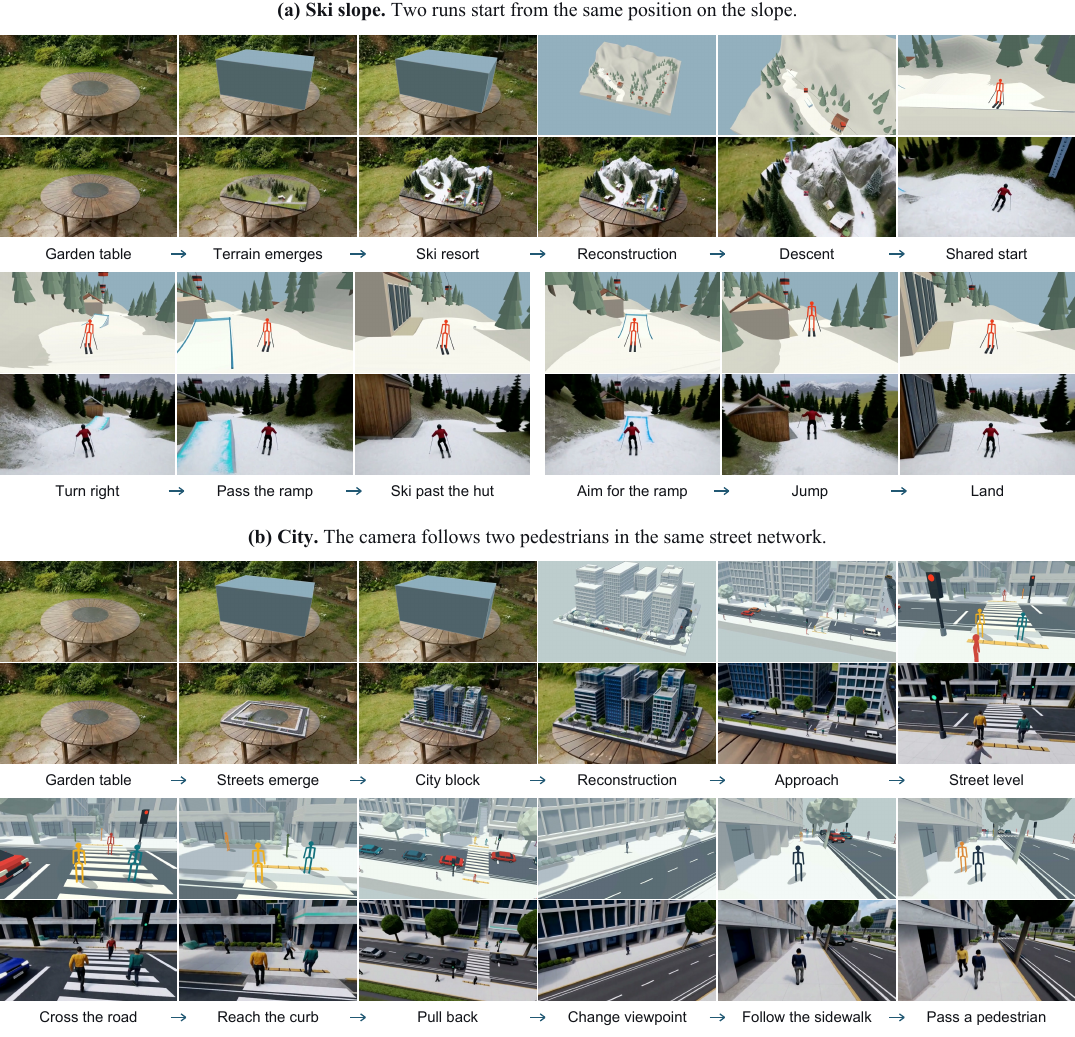}
  \caption{\textbf{From tabletop miniatures to interactive worlds.}
  Each column pairs the proxy on top with the generated frame below.
  In (a), the lower strip shows two runs from the same starting state. The skier passes the ramp on the right in the first three columns and jumps over it in the last three.
  In (b), the camera follows one pedestrian across the street, pulls back over the intersection, and then follows another pedestrian along the sidewalk.}
  \label{fig:miniature-worlds}
\end{figure}

A single box on a garden table specifies the space available for a miniature. With different prompts, the video model fills the box with a ski resort or a city block. We reconstruct each generated scene as an executable world and move the camera inside it to explore the layout at human scale (Figure~\ref{fig:miniature-worlds}).

\clearpage
\section{Physical Edits}
\label{app:physical-edits}

\begin{figure}[!htbp]
  \centering
  \includegraphics[width=\linewidth,height=.766\textheight,keepaspectratio]{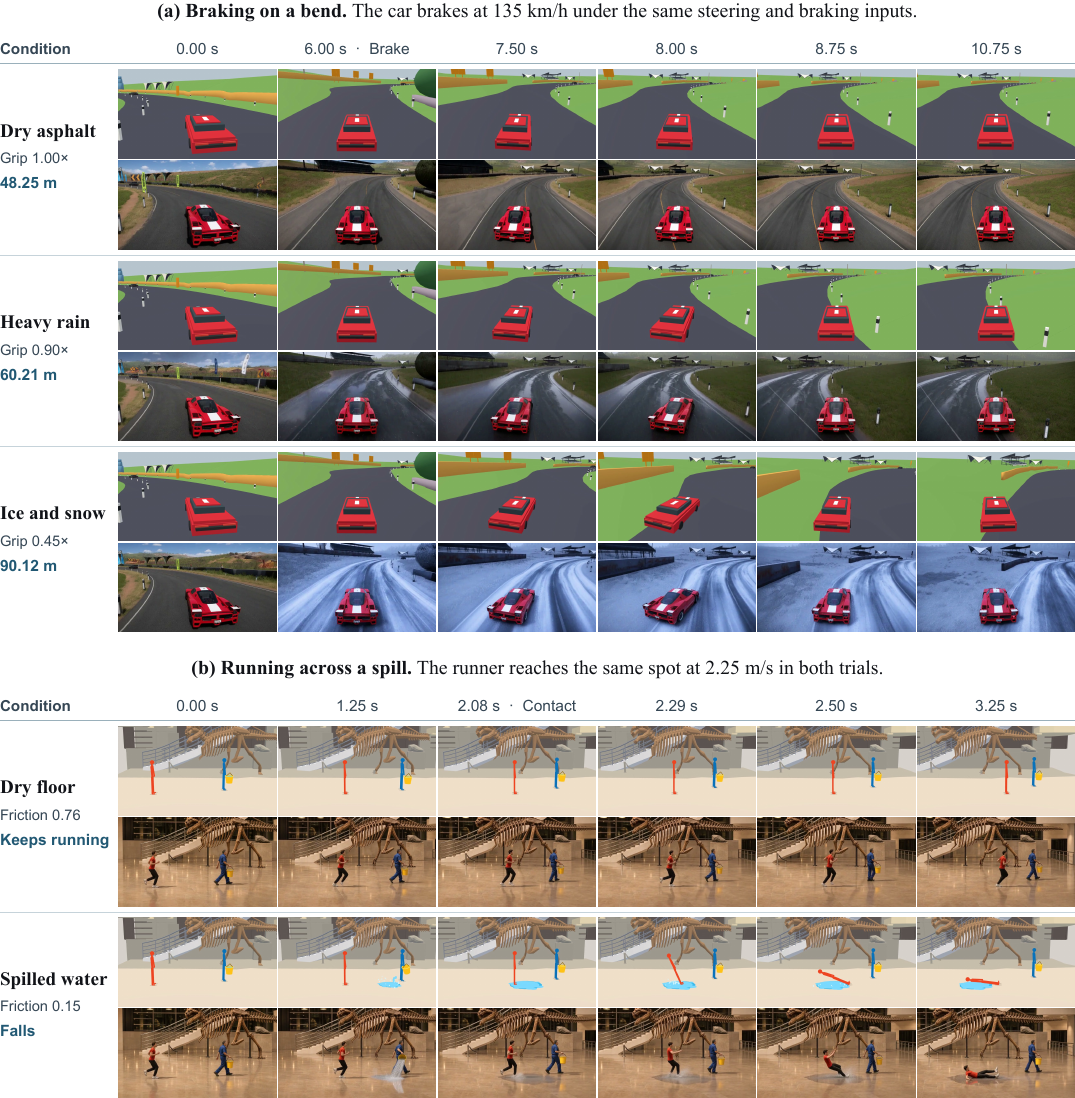}
  \caption{\textbf{Changing surface contact under matched actions.}
  Each pair shows the proxy on top and the generated frame below at matching times.
  In (a), lower tire grip increases the simulated braking distance, including travel on the shoulder.
  In (b), the runner maintains footing on the dry floor but slips and falls on the wet patch.
  The world agent adapts tire grip and surface friction to changes in road and floor conditions observed in the video.}
  \label{fig:physical-edits}
\end{figure}

The world agent identifies changes in surface conditions from visual observations and updates the corresponding physical parameters in the executable world. We then replay identical control inputs across conditions (Figure~\ref{fig:physical-edits}). The simulator determines how the car moves and whether the runner loses balance. The video model depicts the road conditions and fills in the runner's limb movements.

\end{document}